\documentclass{article}

\usepackage[dblblindworkshop, final]{neurips_2026}

\workshoptitle{Interpreting Agent Behavior}

\usepackage[utf8]{inputenc} %
\usepackage[T1]{fontenc}    %
\usepackage[hidelinks]{hyperref}       %
\usepackage{url}            %
\usepackage{booktabs}       %
\usepackage{amsfonts}       %
\usepackage{nicefrac}       %
\usepackage{microtype}      %
\usepackage{xcolor}         %
\usepackage{amsmath} 
\usepackage{amsthm}
\usepackage{graphicx}
\usepackage{subcaption}
\usepackage{listings}
\usepackage{placeins}
\usepackage{needspace}

\lstdefinestyle{prompt}{
  basicstyle=\ttfamily\scriptsize,
  breaklines=true,
  columns=fullflexible,
  keepspaces=true,
  showstringspaces=false,
  frame=single,
  framerule=0.3pt,
  xleftmargin=0.4em,
  xrightmargin=0.4em,
  aboveskip=0.6em,
  belowskip=0.6em
}

\title{From Internal Evidence to Behavioral Commitment\\
in Embodied Skill Selection}

\author{%
  \normalfont
  \textbf{Hanyu Wang}\textsuperscript{1,2}\thanks{Work done during an internship at Honda Research Institute USA.}
  \quad \textbf{Vaishnav Tadiparthi}\textsuperscript{2}
  \quad \textbf{Nakul Agarwal}\textsuperscript{2} \\[0.4em]
  \textbf{Hossein Nourkhiz Mahjoub}\textsuperscript{2}
  \quad \textbf{Ehsan Moradi Pari}\textsuperscript{2} \\[0.6em]
  \textsuperscript{1}The Pennsylvania State University \\
  \textsuperscript{2}Honda Research Institute USA
}

\begin{document}

\maketitle

\begin{abstract}
Agent Skills expose a name and a short description for every skill before any procedure is loaded, and an agent selects a skill from this metadata alone. In this study, we examine where skill selection fails. Across three vision language models and two skill libraries grounded in embodied tasks, selectors choose the correct skill for only 43\% of the tasks on average. A wrong selection may arise because the selector misunderstands the task or because it misreads the skill library, and the two failures call for different remedies. To investigate them, we first probe the hidden states before the skill name is written and find the correct skill linearly decodable for 64\% to 86\% of tasks. Task-relevant information thus remains available even when the selector produces a wrong name. We then test contrastive activation steering, which improves selection accuracy by only 1.6 points on average. Next, we edit the skill library while holding the task and selector fixed. Removing the skills that can never be correct raises accuracy by 13 to 24 points. Swapping the names of the correct skill and a closely related skill makes selectors follow the correct name more often than the correct description. Finally, training with token-level or representation-level supervision improves selection in most settings, while instruction-level probe accuracy remains largely stable. Further analysis of Qwen3-VL-8B indicates greater use of descriptions after training, particularly on EB-ALF, alongside continued sensitivity to skill names. These findings suggest that changes in metadata use contribute to the observed improvements in selection.
\end{abstract}

\section{Introduction}
\label{sec:intro}

Large language models (LLMs) have developed from question-answering systems \citep{achiam2023gpt, team2024gemini, grattafiori2024llama} into reasoning engines for agents that perform complex tasks \citep{yao2022react, jaech2024openai, guo2025deepseek, wang2026preflect, li2026deepagent}. Agent Skills package reusable procedural knowledge as modular resources that an agent loads on demand \citep{zhang2025agent, ling2026agent, zhou2026comprehensive}. Under progressive disclosure, the agent initially sees only the name and a compact description of each skill in its skill library. The full instructions, scripts, and reference materials enter its context after selection. Skill selection therefore determines which procedure the agent will execute, and the value of a skill library depends on the agent selecting the appropriate skill from the metadata.

However, skill selection is not always reliable in practice. Across three vision language models (VLMs) and two skill libraries grounded in EmbodiedBench \citep{yang2025embodiedbench} tasks, the selectors we study choose the most suitable skill (a.k.a. \emph{gold skill}) for only 21\% to 67\% of the tasks. Improving the selector requires knowing where it goes wrong, and we identify two possible sources. The selector may fail to understand which task it faces, or it may understand the task but still fail to pick the matching skill from the library. These sources call for different remedies: stronger task grounding for the first and better skill metadata or selection training for the second. Choosing a remedy thus depends on telling the two sources apart, which selection accuracy cannot achieve. 
We therefore ask,

\begin{quote}
\emph{When a selector picks the wrong skill, does it misunderstand the task, or does it misread the skill library?}
\end{quote}

We investigate this question in three steps. We first test whether information about the required skill remains available along the selector's own response, ending at the hidden state immediately before the skill name is written. The required skill remains decodable even when the selector writes a wrong name. Next, we test whether contrastive activation steering can improve the final choice. We construct a steering vector from the difference between activations elicited by correct and hard-sibling rationales and apply it during inference. This intervention raises skill selection accuracy by only 1.6 points on average. We next examine how the skill library influences the final choice.

To do so, we edit the library while keeping the task, the prompt, and the decoding strategy fixed. Removing the skills that can never be gold raises accuracy by 13 to 24 points without any training. Swapping the names of a gold skill and its hard sibling, a skill from the same action family that differs in one condition, moves selections to the skill that carries the gold name two to four times more often than to the skill that carries the gold description. The selector reads both fields and resolves conflicts between them in favor of the name. Because the competing skills differ from the gold skill mainly in their descriptions, a selector that reads names first cannot tell them apart.

These findings suggest that better use of skill descriptions could improve selection. We test this hypothesis by training the selectors with the same supervision delivered through supervised fine-tuning (SFT) on response tokens and on-policy representation self-distillation (OPRSD) on hidden states. Both fine-tuning strategies improve selection. Further analysis shows increased use of descriptions, particularly on EB-ALF, alongside continued sensitivity to skill names. These findings suggest that changes in metadata use contribute to the observed improvements in selection.

Our contributions are three-fold.
\begin{itemize}
\item We show that information about the required skill remains linearly decodable immediately before the selector writes its choice, even when the choice is wrong. Contrastive activation steering yields only small gains on average.
\item We identify how skill metadata contributes to selection errors through controlled edits. Competing skills that can never be gold capture the selection, and the selector resolves conflicts between a skill name and a skill description in favor of the name.
\item We characterize what selection training changes. Instruction-level decodability remains largely stable, while metadata interventions on Qwen3-VL-8B reveal changes in description use and continued sensitivity to skill names.
\end{itemize}

\section{Background \& Setting}
\label{sec:setting}

\noindent\textbf{Agent Skills.} Agent Skills are structured directories that provide agents with procedural knowledge for specific tasks \citep{zhang2025agent}. Their progressive-disclosure design has three layers. The metadata layer is the YAML front matter of \texttt{SKILL.md}, which provides a name and a compact description that is visible before selection. The body of \texttt{SKILL.md} contains the main procedural instructions, and sibling files provide references, examples, and scripts. The agent sees the metadata of every skill in its skill library and uses it to choose which skill to activate.

\noindent\textbf{Benchmarks and skill libraries.} We study the EB-ALF and EB-Manipulation subsets of EmbodiedBench (EB) \citep{yang2025embodiedbench}. Training and validation tasks come from the ALFRED training split \citep{shridhar2020alfred} for EB-ALF and from physical configurations generated with VLMbench task definitions \citep{zheng2022vlmbench} for EB-Manipulation. The EmbodiedBench subsets provide the final evaluation. Each benchmark has a skill library of 24 skills. Seven skills can be gold in EB-ALF and eight in EB-Manipulation. Every gold skill has a hard sibling that shares its action family and differs in one condition, such as whether a heated object must be placed at a destination or kept in hand. The hard siblings and the remaining background skills are never gold. 
The test sets contain 300 EB-ALF tasks and 228 EB-Manipulation tasks. Appendix~\ref{app:skill-metadata} lists the two skill libraries, and Table~\ref{tab:appendix-data-splits} in Appendix~\ref{app:experimental-details} gives all split sizes.

\noindent\textbf{Selector and evaluation.} Each request contains a task instruction, one initial RGB observation, and the metadata of all 24 skills. The selector generates a rationale followed by one exact skill name. We evaluate Qwen3-VL-8B-Instruct, Qwen3-VL-4B-Instruct, and InternVL3-8B with greedy decoding. We report strict selection accuracy, the fraction of requests assigned the gold skill, where malformed, missing, or unrecognized skill names count as incorrect. Appendix~\ref{app:experimental-details} gives prompts, data construction, and all training details. We write $x$ for a request, $\pi_\theta$ for the selector, and $h^l_{\theta,t}(z)\in\mathbb{R}^d$ for the output of decoder block $l$ at position $t$ of a tokenized sequence $z$.

\section{The Gold Skill Is Decodable Until the Name Is Written}
\label{sec:decodable}

This section tests the first source of failure, a misunderstood task. If the selector loses track of the task before it writes the skill name, the task should be hard to recover from its hidden states at that point. We organize the section as follows. Section~\ref{sec:probe} fits linear probes at successive positions along the selector's own response, ending at the hidden state immediately before the skill name is written. Section~\ref{sec:probe-results} shows that the gold skill remains decodable at every position, far more often than the selector writes it. Since the information is present, Section~\ref{sec:steer} amplifies it with a steering vector during decoding and finds only a small gain, which narrows the cause to how the skill library is read.

\subsection{Linear Probes Along the Response}
\label{sec:probe}

A linear probe measures how accurately a target can be decoded from frozen hidden states \citep{alain2016understanding, marks2023geometry, burns2022discovering}. We use it to follow the task through the selector's own response. Let $\hat y$ be the response to request $x$. We read hidden states at two positions and compare them with the written output. The first position is the last prompt token, at which the selector has read the request and the skill library and is about to begin its rationale. The second is the last token before the skill name, at which the rationale is complete and the selector is about to write its choice. As the point of comparison, we take the written skill name itself and report its strict selection accuracy. At a probed position $t$ and layer $l$ we fit
\begin{equation}
    q^l(x)=\operatorname{softmax}\!\left(W^l h^l_{\theta,t}(x\oplus\hat y)+b^l\right),
    \qquad
    \hat c=\arg\max_c q^l_c(x),
    \label{eq:probe}
\end{equation}
by class-balanced multinomial logistic regression on the training requests. The probe predicts the gold skill among the gold-capable classes, while the selector generates a name from the full 24-skill library. The layer and the regularization strength are selected on validation, and the VLM stays frozen. A response without a complete rationale has no position before the skill name and counts as incorrect for that probe, which matches how strict accuracy treats it. Appendix~\ref{app:positions} reports results at additional positions and with mean pooling. Appendix~\ref{app:experimental-details} provides the probe-fitting protocol and validation-selected settings.

\subsection{Results}
\label{sec:probe-results}

\begin{figure}[t]
    \centering
    \includegraphics[width=0.96\linewidth]{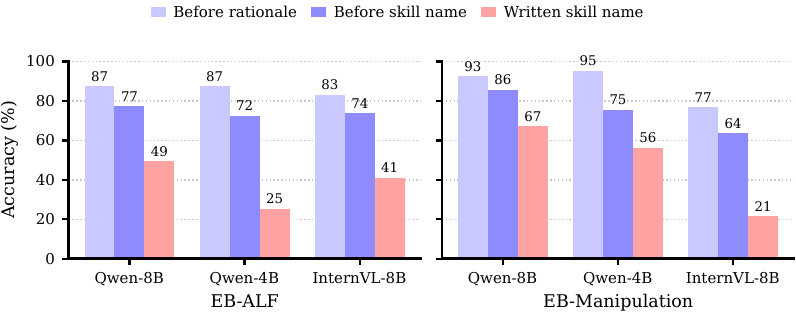}
    \caption{Linear-probe accuracy at the last prompt token and at the last token before the skill name, compared with the accuracy of the written skill name, for the base selectors on the test sets.}
    \label{fig:decodable}
\end{figure}

If the task were lost along the way, the probe would fail at the last position. Figure~\ref{fig:decodable} shows the opposite. The gold skill is decodable from the last prompt token for 77\% to 95\% of requests, and it remains decodable from the state immediately before the skill name for 64\% to 86\%. The written name is then correct for only 21\% to 67\%. Probe accuracy immediately before the skill name exceeds strict selection accuracy by 18 to 47 percentage points across the six settings. Information about the required skill remains accessible immediately before the final choice, even when the selector writes a wrong name.

A bag-of-words classifier fit on the instruction text alone predicts the gold skill for 86.0\% of EB-ALF and 84.2\% of EB-Manipulation test requests (Appendix~\ref{app:lexical}). The task class is therefore recoverable from the instruction itself, and the probes show that the selector retains it. This leads us to the remaining question of why the retained task fails to produce the matching name.

\subsection{Contrastive Activation Steering}
\label{sec:steer}

Linear decodability suggests a direct way to use the retained task. If a direction in the hidden states separates the gold skill from its competitors, adding that direction during decoding should move the written name toward the gold skill. We build a steering vector (SV) by contrastive activation addition \citep{rimsky2024steering}. For each training request $x_i$ we teacher-force two continuations of the same prompt, a reviewed rationale $y_i^+$ that supports the gold skill and a rationale $y_i^-$ that supports its hard sibling, and mean-pool the outputs of decoder block $l$ over the rationale tokens $\mathcal{T}_i^{\pm}$ to obtain $r_i^{l,\pm}$. The vector is the difference of the two, averaged within each gold skill and then across gold skills with equal weight,
\begin{equation}
    v^l=\frac{1}{|\mathcal{C}|}\sum_{c\in\mathcal{C}}\frac{1}{|\mathcal{D}_c|}\sum_{i\in\mathcal{D}_c}\left(r_i^{l,+}-r_i^{l,-}\right),
    \label{eq:sv}
\end{equation}
where $\mathcal{D}_c$ contains the training requests whose gold skill is $c$. At inference we add $\alpha v^l$ to the output of block $l$ at the last prompt token and at every decoding position, with $\alpha=2$ and the layer selected on validation. Appendix~\ref{app:steering-settings} gives the layers and the selection protocol.

\noindent\textbf{Results.} The steering vector changes accuracy by $+4.7$, $+3.7$, and $+0.3$ points on EB-ALF and by $+2.6$, $-5.3$, and $+3.5$ points on EB-Manipulation for Qwen3-VL-8B, Qwen3-VL-4B, and InternVL3-8B, which is 1.6 points on average (Appendix~\ref{app:valfinal}). The limited gain motivates further investigation of how the selector uses the skill library.

\section{How the Selector Reads the Skill Library}
\label{sec:library}

Section~\ref{sec:decodable} showed that task-relevant information remains available before the final choice. We now examine how skill names and descriptions influence that choice. Section~\ref{sec:siblings} examines what the selector chooses when it is wrong and then removes those competitors from the library. Section~\ref{sec:name-swap} swaps the names of a gold skill and its hard sibling to find which field the selector follows when the two disagree. Section~\ref{sec:mechanism} combines the two results into an account of the failure.

\subsection{Competing Skills Capture the Selection}
\label{sec:siblings}

\begin{table}[t]
  \caption{Composition of base-selector errors on the test sets. Related denotes a valid name of a skill that shares the action family of the gold skill and can never be gold, background denotes a valid name of a never-gold skill from another family, other gold denotes a valid name of a different gold-capable skill, and invalid denotes a missing, malformed, or unrecognized name.}
  \label{tab:error-types}
  \centering
  \small
  \begin{tabular}{llcrrrr}
    \toprule
    \textbf{Benchmark} & \textbf{Model} & \textbf{Errors} & \textbf{Related} & \textbf{Background} & \textbf{Other gold} & \textbf{Invalid} \\
    \midrule
    EB-ALF & Qwen3-VL-8B & 152 & 53 (34.9\%) & 33 (21.7\%) & 44 (28.9\%) & 22 (14.5\%) \\
    EB-ALF & Qwen3-VL-4B & 224 & 62 (27.7\%) & 91 (40.6\%) & 46 (20.5\%) & 25 (11.2\%) \\
    EB-ALF & InternVL3-8B & 177 & 81 (45.8\%) & 3 (1.7\%) & 75 (42.4\%) & 18 (10.2\%) \\
    \midrule
    EB-Manipulation & Qwen3-VL-8B & 75 & 43 (57.3\%) & 7 (9.3\%) & 11 (14.7\%) & 14 (18.7\%) \\
    EB-Manipulation & Qwen3-VL-4B & 100 & 63 (63.0\%) & 5 (5.0\%) & 24 (24.0\%) & 8 (8.0\%) \\
    EB-Manipulation & InternVL3-8B & 179 & 71 (39.7\%) & 11 (6.1\%) & 29 (16.2\%) & 68 (38.0\%) \\
    \bottomrule
  \end{tabular}
\end{table}

We begin with what the selector writes when it is wrong. Table~\ref{tab:error-types} sorts the errors of the base selectors by the kind of name they contain. Between 46\% and 68\% of errors are valid names of skills that no request ever calls for. On EB-Manipulation most of these skills share the action family of the gold skill, and on EB-ALF they divide between such related skills and background skills. Confusions among gold-capable skills are less common, between 15\% and 42\% of errors. The selector rarely mistakes one task family for another. It loses to a skill that is never correct.

\begin{figure}[t]
    \centering
    \begin{subfigure}[t]{\linewidth}
        \centering
        \includegraphics[width=0.96\linewidth]{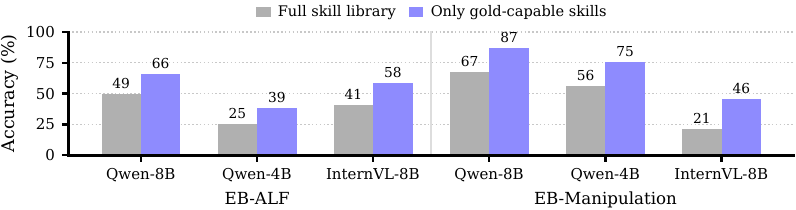}
        \caption{Accuracy with the full skill library and with only the gold-capable skills shown.}
        \label{fig:siblings-removed}
    \end{subfigure}\\[4pt]
    \begin{subfigure}[t]{\linewidth}
        \centering
        \includegraphics[width=0.96\linewidth]{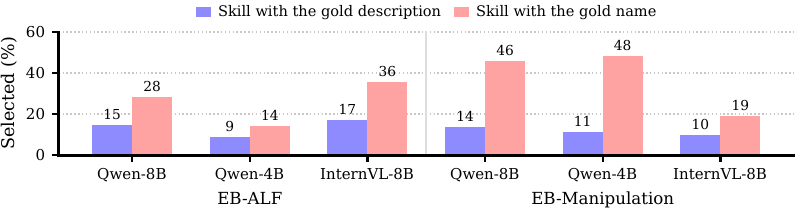}
        \caption{After the names of a gold skill and its hard sibling are swapped, the fraction of requests that select the skill carrying the gold description and the fraction that select the skill carrying the gold name.}
        \label{fig:name-swap}
    \end{subfigure}
    \caption{How the base selectors read the skill library on the test sets.}
    \label{fig:library}
\end{figure}

If these skills capture the selection, removing them should recover accuracy without any change to the selector. We therefore show only the gold-capable skills and keep the request, the image, the prompt template, and the decoding unchanged. Figure~\ref{fig:siblings-removed} reports the result. Accuracy rises in every setting, by 13 to 17 points on EB-ALF and by 19 to 24 points on EB-Manipulation. The selector almost never writes a name that is absent from the library it sees, and the gain therefore comes from choosing among fewer competitors. In other words, a large part of the failure is competition from skills that no request calls for, which the selector loses although it retains the task.

\subsection{The Name Wins When Name and Description Disagree}
\label{sec:name-swap}

Competition alone does not say which field the selector reads. A hard sibling has a name from the same action family as the gold skill and a description that differs in one condition. In this case, the selector must use the description to separate the two. In order to distinguish the effect of name and description in the metadata of a skill, we swap the names of the gold skill and its hard sibling and leave every description in place. After the swap, one skill carries the gold name with the sibling description, and the other carries the sibling name with the gold description. A selector that reads descriptions is expected to pick the second, while a selector that reads names should choose the first.

Figure~\ref{fig:name-swap} reports which one the base selectors pick. They choose the skill with the gold name for 14\% to 36\% of EB-ALF requests and 19\% to 48\% of EB-Manipulation requests, and the skill with the gold description for only 9\% to 17\% and 10\% to 14\%. Compared with how often each selector chose the sibling before the swap, the shift toward the gold name is between 10 and 43 points. The selector still uses descriptions, since blanking every description lowers accuracy by 19 to 33 points in five of the six settings (Appendix~\ref{app:descriptions}). When the two fields disagree, however, the name decides.

\subsection{Failure Analysis}
\label{sec:mechanism}

The two experiments fit together. The selector resolves the skill library by the name first and treats the description as a weaker signal. A competing skill from the same action family has a similar name and differs from the gold skill only in a condition stated in the description. Name-first reading therefore cannot separate the two, and the competing skill captures the selection. The task itself remains represented throughout, which is why the probes in Section~\ref{sec:decodable} read the gold skill while the written name belongs to a competitor. The failure is a property of how the selector reads skill metadata. Since training is the standard way to change a model's behavior, the next section asks whether it changes this property.

\section{What Training Changes}
\label{sec:training}

The account of Section~\ref{sec:mechanism} predicts what an effective remedy should change. Since the selector is driven mostly by the name, a remedy should change how descriptions are read. It also need not add task information, which is already present. This section tests the prediction. Section~\ref{sec:routes} describes two ways of delivering the same supervision, through response tokens and through hidden states. Section~\ref{sec:training-results} reports the selection accuracy of both. Section~\ref{sec:training-reads} applies the measurements of Sections~\ref{sec:decodable} and~\ref{sec:library} to the trained selectors.

\subsection{Two Routes for the Same Supervision}
\label{sec:routes}

For training request $x_i$, let $p_i=(r_i^\star,s_i^\star)$ contain a reviewed correct rationale and the gold skill name. Supervised fine-tuning (SFT) applies response-only cross-entropy to $p_i$, and the supervision therefore reaches the selector through target tokens.

On-policy representation self-distillation (OPRSD) delivers the same supervision through hidden states, following on-policy self-distillation \citep{zhao2026self} and representation-level distillation \citep{yang2026oprd}. The selector first produces a public response $\hat y_i=\operatorname{GreedyDecode}(\pi_\theta(\cdot\mid x_i))$. We replay $\hat y_i$ twice through the current model, once in a detached privileged pass conditioned on $x_i\oplus p_i$ and once in a gradient-enabled public pass conditioned on $x_i$. Let $h^{\lambda,S}_{i,t}$ and $h^{\lambda,P}_{i,t}$ be the public and privileged hidden states used to predict $\hat y_{i,t}$ at representation state $\lambda$. For a minibatch $\mathcal{B}$ we minimize
\begin{equation}
    \mathcal{L}_{\mathrm{OPRSD}}(\theta)
    =
    \frac{1}{|\mathcal B|}
    \sum_{i\in\mathcal B}
    \frac{1}{T_i|\Lambda|d}
    \sum_{t=1}^{T_i}
    \sum_{\lambda\in\Lambda}
    \left\|
        h_{i,t}^{\lambda,S}
        -
        \operatorname{sg}\!\left(h_{i,t}^{\lambda,P}\right)
    \right\|_2^2 ,
    \label{eq:oprsd}
\end{equation}
where $\operatorname{sg}$ stops gradients through the privileged target and $\Lambda$ contains every decoder block, with the final block measured after the final RMSNorm. This representation error is the only training objective, and no token-level loss is used, compared to standard on-policy self-distillation. Both methods fine-tune the full multimodal backbone with a matched optimizer and schedule for two epochs and select checkpoints on validation. At inference, the trained selector receives only $x$ and decodes greedily.

\subsection{Selection Accuracy}
\label{sec:training-results}

\begin{table}[t]
  \caption{Strict selection accuracy (\%) on the test sets for the base selector, the steering vector (SV) of Section~\ref{sec:steer}, supervised fine-tuning (SFT), and on-policy representation self-distillation (OPRSD). Bold marks the highest accuracy in each row.}
  \label{tab:generator-results}
  \centering
  \small
  \begin{tabular}{llcccc}
    \toprule
    \textbf{Benchmark} & \textbf{Model} & \textbf{Base} & \textbf{SV} & \textbf{SFT} & \textbf{OPRSD} \\
    \midrule
    EB-ALF & Qwen3-VL-8B & 49.33 & 54.00 & \textbf{73.33} & 72.67 \\
    EB-ALF & Qwen3-VL-4B & 25.33 & 29.00 & 58.33 & \textbf{68.00} \\
    EB-ALF & InternVL3-8B & 41.00 & 41.33 & \textbf{67.67} & 34.67 \\
    \midrule
    EB-Manipulation & Qwen3-VL-8B & 67.11 & 69.74 & 61.84 & \textbf{72.37} \\
    EB-Manipulation & Qwen3-VL-4B & 56.14 & 50.88 & 43.42 & \textbf{74.56} \\
    EB-Manipulation & InternVL3-8B & 21.49 & 25.00 & 23.68 & \textbf{43.86} \\
    \bottomrule
  \end{tabular}
\end{table}

Table \ref{tab:generator-results} reports strict selection accuracy. Both training routes improve selection in most settings, with their relative performance varying across models and benchmarks. SFT achieves higher accuracy than OPRSD on EB-ALF for two of the three models, whereas OPRSD achieves higher accuracy on EB-Manipulation for all three. We next examine how these training routes affect task-information decodability and the use of skill metadata.

\subsection{Training Changes How the Selector Uses Descriptions}
\label{sec:training-reads}

\begin{figure}[t]
    \centering
    \begin{subfigure}[t]{0.48\linewidth}
        \centering
        \includegraphics[width=\linewidth]{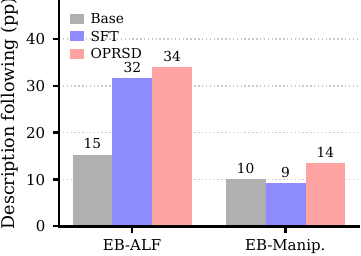}
        \caption{Description following, measured as the increase in the rate of selecting the skill carrying the moved gold description relative to the rate of selecting that same skill before the move, in percentage points.}
        \label{fig:following}
    \end{subfigure}\hfill
    \begin{subfigure}[t]{0.48\linewidth}
        \centering
        \includegraphics[width=\linewidth]{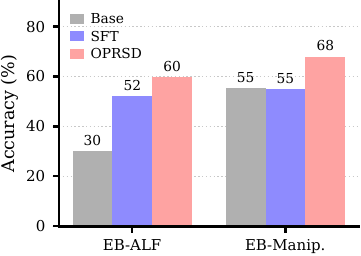}
        \caption{Accuracy when every skill name is replaced by an opaque identifier, which leaves the description as the only field that identifies a skill.}
        \label{fig:opaque}
    \end{subfigure}
    \caption{What training changes, for Qwen3-VL-8B on the test sets.}
    \label{fig:training}
\end{figure}

We first examine how training affects instruction-level decodability. For Qwen3-VL-8B, the probe on task-instruction tokens reads the gold skill for 91.3\% of EB-ALF requests before training, 91.3\% after SFT, and 91.7\% after OPRSD, and for 98.7\% of EB-Manipulation requests in all three cases. Instruction-level probe accuracy thus remains nearly unchanged, while probe accuracy immediately before the skill name shows larger changes in several settings (Appendix \ref{app:positions}).

We next examine how training changes the selector's use of skill descriptions. We permute the descriptions across skills and count how often the selector follows a description to its new skill (Figure~\ref{fig:following}). On EB-ALF, the baseline-adjusted description-following effect increases from 15.3 percentage points before training to 31.7 after SFT and 34.0 after OPRSD.
Figure~\ref{fig:opaque} replaces every skill name with an opaque identifier, which leaves the description as the only field that identifies a skill. The base selector keeps 30.3\% and 55.3\% accuracy on the two benchmarks, SFT keeps 52.0\% and 54.8\%, and OPRSD keeps 59.7\% and 68.0\%. With only gold-capable skills shown, trained selectors outperform the corresponding base selector in eight of twelve settings (Appendix~\ref{app:siblings}).

For Qwen3-VL-8B, the description interventions and opaque-name results indicate greater use of descriptions after training, particularly on EB-ALF. Name swaps continue to shift choices toward the skill carrying the gold name (Appendix~\ref{app:name-swap}). Together, these results show that training can strengthen description use while leaving skill names influential.

\section{Related Work}
\label{sec:related_work}

\noindent\textbf{Agent Skills.} Agent Skills package procedural knowledge as directories of instructions, scripts, and references that agents discover from compact metadata and load through progressive disclosure \citep{zhang2025agent, jiang2026sok, xu2026agent, zhou2026comprehensive}. Benchmarks and ecosystem studies examine skill utility, reuse, safety, and scaling behavior \citep{li2026skillsbench, han2026swe, kevinevaluating, liu2026well, song2026more, ding2026agent}. Recent methods create and evolve skill artifacts from workflows and trajectories \citep{wang2026skillgrad, rao2026skillopt, yang2026skillopt, alzubi2026evoskill, ni2026trace2skill, zhou2026memento, ju2026embodiskill, liu2026rethinking, zhang2026skillcomposer, pu2026skillops}. Earlier embodied agents planned over reusable motor skills, prompted action APIs, or accumulated executable skill programs \citep{singh2022progprompt, liang2023code, wang2023voyager}. At use time, recent work studies skill retrieval and composition \citep{cho2026skillret, meng2026skillrae, liu2026graph}, extending learned and hierarchical tool retrieval over large API collections \citep{hao2023toolkengpt, wang2025toolgen, shi2025retrieval}. Studies of tool selection in text-only agents report that the choice of a tool is often linearly decodable from hidden states before it is generated \citep{wu2026tool, cheng2026model, chen2026looking} and that perturbing tool names and descriptions shifts selection in model-dependent ways \citep{blankenstein2026biasbusters}. We study skill selection in embodied VLM agents with skill libraries that contain hard siblings and relate the written choice to the hidden states and to the metadata the selector reads.

\noindent\textbf{Probing and representation editing.} Linear probes fit simple readouts to frozen activations and measure what information is accessible across layers \citep{alain2016understanding, hupkes2018visualisation, conneau2018you, belinkov2022probing}. Control tasks and intervention-based analyses sharpen how probe accuracy should be interpreted \citep{hewitt2019designing, voita2020information, pimentel2020information}. Supervised readouts recover truth-relevant signals that remain available when generated answers are wrong \citep{marks2023geometry}. Activation steering edits inference-time representations with contrastive differences, optimized directions, or task vectors \citep{rimsky2024steering, li2023inference, wang2025truthflow, zou2023representation, zhang2024truthx}. We use probes along the selector's own response and controlled edits of the skill library as complementary instruments.

\noindent\textbf{On-policy distillation.} On-policy distillation trains on sequences sampled from the current student so that teacher feedback covers the student's own errors \citep{agarwal2024policy}. On-policy self-distillation conditions a detached, shared-weight teacher view on privileged information \citep{zhao2026self}, and recent variants build privileged views from demonstrations, feedback, or rationales \citep{liu2026restoring, liu2026teacher}. Representation-level extensions match teacher and student hidden states on student rollouts \citep{yang2026oprd, li2026phf}. We use representation-level on-policy self-distillation as one of two routes for delivering identical supervision.

\section{Conclusion and Limitations}
\label{sec:conclusion}

In this work, we investigated why embodied agents select the wrong skill across three vision language models and two skill libraries. Linear probes showed that information about the required skill remains decodable immediately before the final choice, even when that choice is wrong. Contrastive activation steering yielded only small gains on average. Controlled edits of the skill library showed that removing competing skills improves selection and that selectors favor names when names and descriptions disagree. Training through response tokens or hidden states improved selection in most settings, while instruction-level decodability remained largely stable. Further analysis of Qwen3-VL-8B showed greater use of descriptions, particularly on EB-ALF, alongside continued sensitivity to skill names. Together, these findings highlight how the use of skill metadata shapes the translation of available task information into a final choice.

Our experiments use fixed skill libraries designed with knowledge of the benchmark tasks. Fine-tuning uses small training and validation sets, and its stability across data samples remains to be tested. We evaluate skill selection from a task instruction and an initial observation. Transfer to new skill libraries and improvements in downstream task execution remain open questions.

\bibliographystyle{plainnat}
\bibliography{reference}

\appendix

\clearpage
\section{Experimental Details}
\label{app:experimental-details}

\subsection{Data and Evaluation Boundary}

Table~\ref{tab:appendix-data-splits} summarizes the data used for method
construction and final evaluation. EB-ALF source examples come from the
ALFRED training split. The initial allocation contained 500 training and 100
validation trajectories. We replaced 91 incomplete or conflicting task
descriptions with a clearer official description from the same already-split
trajectory and excluded ten trajectories for which no official description
specified the complete mission. This leaves 491 training and 99 validation
examples.
EB-Manipulation source examples are newly generated physical configurations.
We execute eight public VLMbench task definitions through the matching task
tree in the EmbodiedBench runtime. Each task contributes 30
training and seven validation configurations. The split unit is the
physical configuration, and the two partitions contain disjoint physical
configurations. The validation instructions are harder
natural-language rewrites of the held-out source parents and retain their
images, labels, and skill libraries.

\begin{table}[h]
  \caption{Data used in the formal experiments. Each selector receives the
  full 24-skill library. Training and validation counts refer to source
  parents, and final counts refer to EmbodiedBench requests.}
  \label{tab:appendix-data-splits}
  \centering
  \small
  \resizebox{\linewidth}{!}{%
  \begin{tabular}{lrrrrl}
    \toprule
    \textbf{Benchmark} & \textbf{Train} & \textbf{Validation} & \textbf{Final} &
    \textbf{Gold classes} & \textbf{Source} \\
    \midrule
    EB-ALF & 491 & 99 & 300 & 7 & ALFRED train \\
    EB-Manipulation & 240 & 56 & 228 & 8 & Generated VLMbench configurations \\
    \bottomrule
  \end{tabular}%
  }
\end{table}

Human inspection of the two EmbodiedBench evaluations informed task
understanding and skill library design. The evaluations are therefore
benchmark-aware rather than untouched. Their examples, images, labels, and
trajectories are excluded from all model-facing training, Probe fitting,
steering construction, source validation, checkpoint selection, and automated
hyperparameter selection. The EB-ALF validation allocation received
structural and lexical inspection before the protocol was frozen.

The public input contains one initial RGB observation, the task instruction,
and the names and descriptions of all 24 skills. Seven EB-ALF skills and eight
EB-Manipulation skills can be gold labels. The remaining skills include matched
hard siblings and additional same-domain distractors. Skill library construction is
described in Section~\ref{sec:setting} and the complete metadata appears in
Appendix~\ref{app:skill-metadata}.

\subsection{Models and Generation}

We evaluate the following models.
\begin{itemize}
  \item Qwen3-VL-8B-Instruct%
  \footnote{\url{https://huggingface.co/Qwen/Qwen3-VL-8B-Instruct}}.

  \item Qwen3-VL-4B-Instruct%
  \footnote{\url{https://huggingface.co/Qwen/Qwen3-VL-4B-Instruct}}.

  \item InternVL3-8B%
  \footnote{\url{https://huggingface.co/OpenGVLab/InternVL3-8B}}.
\end{itemize}
Qwen3-VL uses its native multimodal processor and chat template. InternVL3
uses its official model implementation, dynamic image tiling, and chat
template. Model computation uses bfloat16.
All reported selector outputs use greedy decoding with at most 160 new tokens.
The opening \texttt{<reasoning>} tag is prefilled, after which the model emits
one continuous rationale and decision sequence.

We parse the last complete lowercase \texttt{<skill>...</skill>} span and
require an exact, case-sensitive match to one visible skill name. A missing or
malformed span and a name outside the presented skill library are invalid. Strict
skill-selection accuracy uses the full evaluation denominator, so invalid
responses count as errors.

\subsection{Probe Settings}

We fit probes at four positions along the selector's own response. The instruction mean is the uniform mean of decoder-block outputs at the task-instruction content tokens and excludes the task prefix, chat-template tokens, and the prefilled reasoning tag. The before-rationale position is the last prompt token. The rationale mean is the uniform mean over lexical tokens inside the generated rationale. The before-name position is the last generated token before the skill name. Responses without a complete rationale are excluded when fitting the rationale and before-name probes and count as errors in coverage-adjusted evaluation.

For each position and layer, we standardize the training features and fit a class-balanced multinomial logistic regression with L2 regularization over the grid $C\in\{0.01,0.1,1,10\}$. The probe predicts only the seven or eight gold-capable skills. Table~\ref{tab:appendix-probe-settings} gives the settings selected on validation for the base selectors. Layer numbers refer to decoder blocks, with the embedding output excluded from the count. The VLM is frozen throughout probe fitting and evaluation.

\begin{table}[h]
  \caption{Validation-selected probe settings for the base selectors and steering layers. Each probe entry gives the decoder-block layer and regularization parameter $C$.}
  \label{tab:appendix-probe-settings}
  \centering
  \small
  \setlength{\tabcolsep}{4pt}
  \resizebox{\linewidth}{!}{%
  \begin{tabular}{llccccc}
    \toprule
    \textbf{Model} & \textbf{Benchmark} & \textbf{Instruction mean} & \textbf{Before rationale} & \textbf{Rationale mean} & \textbf{Before name} & \textbf{Steering layer} \\
    \midrule
    Qwen3-VL-8B & EB-ALF & L18, 1 & L24, 0.1 & L18, 10 & L20, 10 & L18 \\
    Qwen3-VL-8B & EB-Manipulation & L30, 10 & L27, 10 & L22, 1 & L22, 0.01 & L22 \\
    Qwen3-VL-4B & EB-ALF & L18, 1 & L30, 10 & L35, 10 & L19, 1 & L35 \\
    Qwen3-VL-4B & EB-Manipulation & L16, 10 & L25, 10 & L36, 10 & L18, 0.1 & L36 \\
    InternVL3-8B & EB-ALF & L16, 10 & L27, 0.1 & L27, 0.1 & L24, 0.01 & L27 \\
    InternVL3-8B & EB-Manipulation & L14, 10 & L14, 10 & L28, 1 & L28, 0.1 & L28 \\
    \bottomrule
  \end{tabular}%
  }
\end{table}

\subsection{Steering Settings}
\label{app:steering-settings}

Direction construction uses the same rationale-token mean as the
rationale-mean probe. For each source-training request, we teacher-force the
reviewed correct rationale and a matched hard-sibling rationale in separate
passes. Both continuations stop at the opening skill tag, before any skill
name is supplied. We subtract the sibling representation from the correct
representation, average the differences within each gold class, and then
average the class directions with equal weight. This produces one global
direction for each model and benchmark. EB-ALF uses 491 matched pairs.
EB-Manipulation uses 238 pairs because two source requests have no visually
supported hard sibling.

All six reported steering experiments use the raw direction with
$\alpha=2$. The direction is added at the final prompt position and at every
subsequent decoding position. The scope and coefficient are selected once on
Qwen3-VL-8B source validation and transferred unchanged to Qwen3-VL-4B and
InternVL3-8B. The intervention layer is selected separately for each model and
benchmark as shown in Table~\ref{tab:appendix-probe-settings}. The prompt,
representation, contrast definition, class balancing, injection scope,
coefficient, decoding rule, and output parser are otherwise shared across all
reported settings.

\subsection{Rationale Authoring}

Source rationales were generated with \texttt{gpt-5.6-sol} at
\texttt{xhigh} reasoning effort using the prompt in
Appendix~\ref{app:prompts}. Each authoring request includes one source image,
the public instruction, all 24 skills, the correct skill, and a proposed
matched hard sibling. A sibling rationale is retained only when the alternative
is supported by the public instruction and image. Each rationale contains two
to five English sentences and 40 to 100 Qwen3-VL-8B tokens. It cannot contain
an exact skill name or identifier.

The accepted EB-ALF set contains 491 training correct rationales, 491 training
sibling rationales, and 99 validation correct rationales. The accepted
EB-Manipulation set contains 240 training correct rationales, 238 training
sibling rationales, and 56 validation correct rationales. Review checks
format, visual grounding, mission-contract fidelity, and the hard-sibling
distinction. Failed items are regenerated with the same prompt and model.
Model text is retained without silent manual rewriting.

\subsection{SFT and OPRSD Training}

SFT and OPRSD use full-parameter training of the multimodal backbone. SFT
minimizes response-only cross entropy over the correct rationale and final
skill name. OPRSD first generates a greedy public response with the current
actor. A detached privileged pass and a gradient-enabled public pass then
replay the same response token sequence. Privileged input adds only the
reviewed correct rationale and gold skill name. The OPRSD objective is raw
hidden-state MSE at all decoder blocks, with the final block measured after
the final RMSNorm. It has no additional language-model, KL, or reward loss,
and its vocabulary projection remains fixed.

Both methods train for two epochs with AdamW, learning rate
$1\times10^{-6}$, $\beta=(0.9,0.999)$, weight decay $0.01$, and gradient-norm
clipping at $0.1$. We use a cosine schedule with a 10\% warmup and minimum
learning-rate ratio $0.1$. Each run uses bfloat16 FSDP2 on three NVIDIA A6000
GPUs, one example per GPU microbatch, effective global batch size 24, and seed
0. EB-ALF registers checkpoints after 21 and 42 updates. EB-Manipulation
registers checkpoints after 10 and 20 updates. Selection first maximizes
semantic-name validation accuracy, then minimizes invalid outputs, and then
prefers the earlier registered checkpoint.

\begin{table}[h]
  \caption{Source-validation checkpoint selections used for final evaluation.}
  \label{tab:appendix-checkpoints}
  \centering
  \small
    \begin{tabular}{llrr}
    \toprule
    \textbf{Model} & \textbf{Benchmark} & \textbf{SFT step} &
    \textbf{OPRSD step} \\
    \midrule
    Qwen3-VL-8B & EB-ALF & 42 & 21 \\
    Qwen3-VL-8B & EB-Manipulation & 10 & 10 \\
    Qwen3-VL-4B & EB-ALF & 42 & 42 \\
    Qwen3-VL-4B & EB-Manipulation & 10 & 20 \\
    InternVL3-8B & EB-ALF & 42 & 42 \\
    InternVL3-8B & EB-Manipulation & 20 & 20 \\
    \bottomrule
  \end{tabular}
\end{table}

\subsection{Output Validity}

Table~\ref{tab:app-valfinal} reports invalid-output rates and counts alongside strict and valid-only test accuracy. Missing or malformed skill spans and names outside the visible library count as invalid. These outputs count as errors in strict accuracy and are excluded from the valid-only denominator.

\clearpage
\section{Additional Diagnostics}\label{app:diagnostics}

We report probe results, metadata interventions, and training comparisons. All results use the test sets unless a validation split is specified. EB-Man abbreviates EB-Manipulation. Rates and accuracies are percentages, and differences are percentage points (pp). A dash denotes a result that is unavailable.

\FloatBarrier
\Needspace{24\baselineskip}
\subsection{Probes along the response}\label{app:positions}

\begin{table}[htbp]
\centering
\small
\setlength{\tabcolsep}{4pt}
\caption{Probe accuracy along the selector's response. Rationale-mean and before-name scores count requests without a complete rationale as errors. Parentheses give accuracy on requests with a complete rationale when coverage is below 100\%. Instr.\ token uses the last task-instruction token, and Instr.\ mean averages task-instruction tokens.}
\label{tab:app-positions}
\resizebox{\linewidth}{!}{%
\begin{tabular}{lllrrrrrr}
\toprule
Model & Bench & Selector & \shortstack{Instr.\\mean} & \shortstack{Before\\rationale} & \shortstack{Rationale\\mean} & \shortstack{Before\\name} & \shortstack{Instr.\\token} & \shortstack{Strict\\accuracy} \\
\midrule
Qwen3-VL-8B & EB-ALF & Base & 91.33 & 87.33 & 87.33 (90.97) & 77.33 (80.56) & 77.33 & 49.33 \\
Qwen3-VL-8B & EB-ALF & SFT & 91.33 & 91.67 & 92.33 (93.90) & 88.67 (90.17) & 78.33 & 73.33 \\
Qwen3-VL-8B & EB-ALF & OPRSD & 91.67 & 92.33 & 90.67 (92.20) & 87.00 (88.47) & 77.67 & 72.67 \\
Qwen3-VL-8B & EB-Man & Base & 98.68 & 92.54 & 90.79 (93.67) & 85.53 (88.24) & 69.30 & 67.11 \\
Qwen3-VL-8B & EB-Man & SFT & 98.68 & 92.98 & 87.72 (92.59) & 82.46 (87.04) & 64.04 & 61.84 \\
Qwen3-VL-8B & EB-Man & OPRSD & 98.68 & 89.91 & 89.91 (91.52) & 85.96 (87.50) & 66.67 & 72.37 \\
Qwen3-VL-4B & EB-ALF & Base & 91.67 & 87.33 & 87.33 (91.61) & 72.33 (75.87) & 77.67 & 25.33 \\
Qwen3-VL-4B & EB-ALF & SFT & 92.00 & 90.67 & 88.67 (93.99) & 82.33 (87.28) & 81.33 & 58.33 \\
Qwen3-VL-4B & EB-ALF & OPRSD & 92.00 & 92.67 & 78.67 (93.28) & 77.00 (91.30) & 84.00 & 68.00 \\
Qwen3-VL-4B & EB-Man & Base & 99.56 & 95.18 & 89.91 (92.76) & 75.44 (77.83) & 71.49 & 56.14 \\
Qwen3-VL-4B & EB-Man & SFT & 99.56 & 95.61 & 90.79 (94.52) & 73.68 (76.71) & 71.05 & 43.42 \\
Qwen3-VL-4B & EB-Man & OPRSD & 99.12 & 96.05 & 96.49 (96.92) & 89.91 (90.31) & 71.49 & 74.56 \\
InternVL3-8B & EB-ALF & Base & 92.00 & 83.00 & 88.33 (90.14) & 73.67 (75.17) & 77.00 & 41.00 \\
InternVL3-8B & EB-ALF & SFT & 92.33 & 92.33 & 95.67 & 84.33 & 79.67 & 67.67 \\
InternVL3-8B & EB-ALF & OPRSD & 94.33 & 95.33 & 91.00 & 85.67 & 83.00 & 34.67 \\
InternVL3-8B & EB-Man & Base & 97.81 & 76.75 & 76.75 (86.21) & 63.60 (71.43) & 75.44 & 21.49 \\
InternVL3-8B & EB-Man & SFT & 96.49 & 79.82 & 79.82 (87.50) & 80.70 (88.46) & 80.26 & 23.68 \\
InternVL3-8B & EB-Man & OPRSD & 97.81 & 92.98 & 94.74 & 85.09 & 76.32 & 43.86 \\
\bottomrule
\end{tabular}%
}
\par\smallskip
\begin{minipage}{\linewidth}\footnotesize
Instruction-mean probe accuracy remains high after training, while before-name accuracy changes more in several settings. The instruction-token control separates the choice of pooling from the position along the response. Probe fitting and coverage are described in Appendix~\ref{app:experimental-details}.
\end{minipage}
\end{table}

\FloatBarrier
\Needspace{24\baselineskip}
\subsection{Description edits}\label{app:descriptions}

\begin{table}[htbp]
\centering
\small
\setlength{\tabcolsep}{4pt}
\caption{Description edits with the full skill library. Permuted gold measures selection of the original gold skill after descriptions are cyclically permuted. Permuted moved measures selection of the skill carrying the moved gold description. Description following subtracts the rate of selecting that same skill before permutation and is reported in pp.}
\label{tab:app-descriptions}
\resizebox{\linewidth}{!}{%
\begin{tabular}{lllrrrrr}
\toprule
Model & Bench & Selector & \shortstack{Full\\library} & Blanked & \shortstack{Permuted\\gold} & \shortstack{Permuted\\moved} & \shortstack{Description\\following (pp)} \\
\midrule
Qwen3-VL-8B & EB-ALF & Base & 49.33 & 17.33 & 19.33 & 17.67 & +15.33 \\
Qwen3-VL-4B & EB-ALF & Base & 25.33 & 6.33 & 15.00 & 8.00 & +6.00 \\
InternVL3-8B & EB-ALF & Base & 41.00 & 20.33 & 28.67 & 7.00 & +4.67 \\
Qwen3-VL-8B & EB-Man & Base & 67.11 & 33.77 & 34.21 & 12.72 & +10.09 \\
Qwen3-VL-4B & EB-Man & Base & 56.14 & 28.95 & 34.21 & 10.09 & +7.89 \\
InternVL3-8B & EB-Man & Base & 21.49 & 21.49 & 12.72 & 4.39 & +1.75 \\
Qwen3-VL-8B & EB-ALF & SFT & 73.33 & -- & -- & -- & +31.67 \\
Qwen3-VL-8B & EB-ALF & OPRSD & 72.67 & -- & -- & -- & +34.00 \\
Qwen3-VL-8B & EB-Man & SFT & 61.84 & -- & -- & -- & +9.21 \\
Qwen3-VL-8B & EB-Man & OPRSD & 72.37 & -- & -- & -- & +13.60 \\
\bottomrule
\end{tabular}%
}
\par\smallskip
\begin{minipage}{\linewidth}\footnotesize
Blanking descriptions lowers Base accuracy in five of six settings. Both training routes increase description following on EB-ALF for Qwen3-VL-8B. On EB-Manipulation, OPRSD increases the effect and SFT leaves it close to Base.
\end{minipage}
\end{table}

\FloatBarrier
\Needspace{24\baselineskip}
\subsection{Gold-only skill libraries}\label{app:siblings}

\begin{table}[htbp]
\centering
\small
\setlength{\tabcolsep}{4pt}
\caption{Strict accuracy with the full library and with only gold-capable skills. Counts give correct selections over all test requests. Invalid and valid-only rates refer to the gold-only library. Change is gold-only minus full-library accuracy in pp.}
\label{tab:app-siblings-removed}
\resizebox{\linewidth}{!}{%
\begin{tabular}{lllrrrrr}
\toprule
Model & Bench & Selector & Full library & Gold-only & Invalid & Valid-only & Change (pp) \\
\midrule
Qwen3-VL-8B & EB-ALF & Base & 49.33 (148/300) & 66.00 (198/300) & 7.33 & 71.22 & +16.67 \\
Qwen3-VL-8B & EB-ALF & OPRSD & 72.67 (218/300) & 90.00 (270/300) & 0.00 & 90.00 & +17.33 \\
Qwen3-VL-8B & EB-ALF & SFT & 73.33 (220/300) & 88.67 (266/300) & 0.00 & 88.67 & +15.33 \\
Qwen3-VL-4B & EB-ALF & Base & 25.33 (76/300) & 38.67 (116/300) & 33.67 & 58.29 & +13.33 \\
Qwen3-VL-4B & EB-ALF & OPRSD & 68.00 (204/300) & 76.00 (228/300) & 15.33 & 89.76 & +8.00 \\
Qwen3-VL-4B & EB-ALF & SFT & 58.33 (175/300) & 75.67 (227/300) & 4.33 & 79.09 & +17.33 \\
InternVL3-8B & EB-ALF & Base & 41.00 (123/300) & 58.33 (175/300) & 5.00 & 61.40 & +17.33 \\
InternVL3-8B & EB-ALF & OPRSD & 34.67 (104/300) & 47.67 (143/300) & 24.00 & 62.72 & +13.00 \\
InternVL3-8B & EB-ALF & SFT & 67.67 (203/300) & 72.00 (216/300) & 0.33 & 72.24 & +4.33 \\
Qwen3-VL-8B & EB-Man & Base & 67.11 (153/228) & 86.84 (198/228) & 0.88 & 87.61 & +19.74 \\
Qwen3-VL-8B & EB-Man & OPRSD & 72.37 (165/228) & 89.04 (203/228) & 0.44 & 89.43 & +16.67 \\
Qwen3-VL-8B & EB-Man & SFT & 61.84 (141/228) & 80.70 (184/228) & 4.39 & 84.40 & +18.86 \\
Qwen3-VL-4B & EB-Man & Base & 56.14 (128/228) & 75.44 (172/228) & 0.00 & 75.44 & +19.30 \\
Qwen3-VL-4B & EB-Man & OPRSD & 74.56 (170/228) & 84.21 (192/228) & 0.44 & 84.58 & +9.65 \\
Qwen3-VL-4B & EB-Man & SFT & 43.42 (99/228) & 55.26 (126/228) & 0.88 & 55.75 & +11.84 \\
InternVL3-8B & EB-Man & Base & 21.49 (49/228) & 45.61 (104/228) & 10.09 & 50.73 & +24.12 \\
InternVL3-8B & EB-Man & OPRSD & 43.86 (100/228) & 71.05 (162/228) & 2.19 & 72.65 & +27.19 \\
InternVL3-8B & EB-Man & SFT & 23.68 (54/228) & 40.35 (92/228) & 16.67 & 48.42 & +16.67 \\
\bottomrule
\end{tabular}%
}
\par\smallskip
\begin{minipage}{\linewidth}\footnotesize
Restricting the library to gold-capable skills raises strict accuracy in every reported setting. This diagnostic uses knowledge of the evaluation's gold-capable classes to reduce the library to seven skills for EB-ALF and eight for EB-Manipulation.
\end{minipage}
\end{table}

\FloatBarrier
\Needspace{24\baselineskip}
\subsection{Name swap}\label{app:name-swap}

\begin{table}[htbp]
\centering
\small
\setlength{\tabcolsep}{4pt}
\caption{Name swaps between the gold skill and its matched hard sibling. Description-gold and name-gold are selection rates for the skills carrying the gold description and gold name after the swap. Name shift subtracts the rate of selecting the matched sibling before the swap from its selection rate after the swap, in pp.}
\label{tab:app-name-swap}
\resizebox{\linewidth}{!}{%
\begin{tabular}{lllrrrrr}
\toprule
Model & Bench & Selector & \shortstack{Full\\library} & \shortstack{Description\\gold} & \shortstack{Name\\gold} & Invalid & \shortstack{Name shift\\(pp)} \\
\midrule
Qwen3-VL-8B & EB-ALF & Base & 49.33 & 14.67 & 28.33 & 13.67 & +26.00 \\
Qwen3-VL-4B & EB-ALF & Base & 25.33 & 8.67 & 14.33 & 13.33 & +9.67 \\
InternVL3-8B & EB-ALF & Base & 41.00 & 17.33 & 35.67 & 5.33 & +21.67 \\
Qwen3-VL-8B & EB-Man & Base & 67.11 & 13.60 & 45.61 & 7.89 & +43.42 \\
Qwen3-VL-4B & EB-Man & Base & 56.14 & 11.40 & 48.25 & 4.39 & +40.79 \\
InternVL3-8B & EB-Man & Base & 21.49 & 9.65 & 19.30 & 28.51 & +10.96 \\
Qwen3-VL-8B & EB-ALF & OPRSD & 72.67 & 35.00 & 34.33 & -- & +29.33 \\
Qwen3-VL-8B & EB-ALF & SFT & 73.33 & 35.33 & 40.00 & -- & +36.00 \\
Qwen3-VL-8B & EB-Man & OPRSD & 72.37 & 11.84 & 57.46 & -- & +54.39 \\
Qwen3-VL-8B & EB-Man & SFT & 61.84 & 13.16 & 44.74 & -- & +40.35 \\
\bottomrule
\end{tabular}%
}
\par\smallskip
\begin{minipage}{\linewidth}\footnotesize
Name shift is positive in all reported settings. The trained Qwen3-VL-8B selectors remain sensitive to the moved name, alongside the changes in description use reported in Table~\ref{tab:app-descriptions}.
\end{minipage}
\end{table}

\FloatBarrier
\Needspace{24\baselineskip}
\subsection{Opaque names}\label{app:opaque}

\begin{table}[htbp]
\centering
\small
\setlength{\tabcolsep}{4pt}
\caption{Qwen3-VL-8B with opaque skill names. Intact descriptions uses the full library with descriptions unchanged. Blanked and Permuted apply description edits under opaque names, with the original gold skill as the target. Reference is semantic-name accuracy for Intact descriptions and opaque-name accuracy with intact descriptions for the edited conditions. Change is strict accuracy minus Reference, in pp.}
\label{tab:app-opaque}
\resizebox{\linewidth}{!}{%
\begin{tabular}{lllrrrrr}
\toprule
Selector & Bench & Condition & \shortstack{Strict\\accuracy} & Invalid & Valid-only & Reference & \shortstack{Change\\(pp)} \\
\midrule
Base & EB-ALF & Intact descriptions & 30.33 (91/300) & 20.00 & 37.92 & 49.33 & -19.00 \\
OPRSD & EB-ALF & Intact descriptions & 59.67 (179/300) & 9.67 & 66.05 & 72.67 & -13.00 \\
SFT & EB-ALF & Intact descriptions & 52.00 (156/300) & 12.00 & 59.09 & 73.33 & -21.33 \\
Base & EB-Man & Intact descriptions & 55.26 (126/228) & 10.09 & 61.46 & 67.11 & -11.84 \\
OPRSD & EB-Man & Intact descriptions & 67.98 (155/228) & 0.88 & 68.58 & 72.37 & -4.39 \\
SFT & EB-Man & Intact descriptions & 54.82 (125/228) & 10.96 & 61.58 & 61.84 & -7.02 \\
Base & EB-ALF & Blanked & 4.33 & 1.00 & -- & 30.33 & -26.00 \\
Base & EB-ALF & Permuted & 2.67 & 17.67 & -- & 30.33 & -27.67 \\
OPRSD & EB-ALF & Blanked & 4.67 & 0.00 & -- & 59.67 & -55.00 \\
OPRSD & EB-ALF & Permuted & 1.00 & 10.67 & -- & 59.67 & -58.67 \\
Base & EB-Man & Blanked & 4.82 & 3.07 & -- & 55.26 & -50.44 \\
Base & EB-Man & Permuted & 1.32 & 12.72 & -- & 55.26 & -53.95 \\
OPRSD & EB-Man & Blanked & 3.07 & 1.75 & -- & 67.98 & -64.91 \\
OPRSD & EB-Man & Permuted & 0.44 & 3.07 & -- & 67.98 & -67.54 \\
\bottomrule
\end{tabular}%
}
\par\smallskip
\begin{minipage}{\linewidth}\footnotesize
Under opaque names, OPRSD has higher strict accuracy than Base on both benchmarks, and SFT improves on EB-ALF. Blanking or permuting descriptions sharply reduces accuracy for Base and OPRSD. Results for these description edits are available for Base and OPRSD only.
\end{minipage}
\end{table}

\begin{table}[htbp]
\centering
\small
\setlength{\tabcolsep}{4pt}
\caption{Description following under opaque names for Qwen3-VL-8B. Original target is accuracy after permutation using the original gold skill. Moved target is the selection rate for the skill carrying the moved gold description. Already chose is the rate of selecting that same skill before permutation. Description following is Moved target minus Already chose, in pp. All rates use the full test set.}
\label{tab:app-opaque-follow}
\begin{tabular}{llrrrr}
\toprule
Selector & Bench & \shortstack{Original\\target} & \shortstack{Moved\\target} & \shortstack{Already\\chose} & \shortstack{Description\\following (pp)} \\
\midrule
Base & EB-ALF & 2.67 & 28.00 & 1.33 & +26.67 \\
OPRSD & EB-ALF & 1.00 & 58.67 & 1.00 & +57.67 \\
Base & EB-Man & 1.32 & 52.63 & 2.19 & +50.44 \\
OPRSD & EB-Man & 0.44 & 68.86 & 0.88 & +67.98 \\
\bottomrule
\end{tabular}
\par\smallskip
\begin{minipage}{\linewidth}\footnotesize
Moving the gold description increases selection of its new skill in all four settings, with larger description-following effects after OPRSD on both benchmarks.
\end{minipage}
\end{table}

\FloatBarrier
\Needspace{24\baselineskip}
\subsection{Lexical controls}\label{app:lexical}

\begin{table}[htbp]
\centering
\small
\setlength{\tabcolsep}{4pt}
\caption{Lexical controls with semantic skill names. The supervised classifier predicts the gold skill from the instruction text. BM25 and TF-IDF rank all 24 skills using names or descriptions and report top-1 accuracy. Counts give correct classifier predictions over all requests in the split.}
\label{tab:app-lexical}
\resizebox{\linewidth}{!}{%
\begin{tabular}{llrrrrr}
\toprule
Bench & Split & \shortstack{Instruction-only\\classifier} & \shortstack{Name\\BM25} & \shortstack{Name\\TF-IDF} & \shortstack{Description\\BM25} & \shortstack{Description\\TF-IDF} \\
\midrule
EB-ALF & Validation & 84.85 (84/99) & 19.19 & 19.19 & 9.09 & 6.06 \\
EB-ALF & Test & 86.00 (258/300) & 17.67 & 18.00 & 9.33 & 9.67 \\
EB-Man & Validation & 92.86 (52/56) & 0.00 & 0.00 & 12.50 & 12.50 \\
EB-Man & Test & 84.21 (192/228) & 2.19 & 1.75 & 14.91 & 13.60 \\
\bottomrule
\end{tabular}%
}
\par\smallskip
\begin{minipage}{\linewidth}\footnotesize
The instruction-only classifier shows that the task text carries information predictive of the gold skill. The retrieval controls measure how well lexical matching ranks the correct entry in the full skill library.
\end{minipage}
\end{table}

\FloatBarrier
\Needspace{24\baselineskip}
\subsection{Validation, test, and valid-only accuracy}\label{app:valfinal}

\begin{table}[h]
  \caption{Paired differences in strict test accuracy (percentage points) with 95\% bootstrap intervals over physical groups (10{,}000 draws). SV denotes the steering vector of Section~\ref{sec:steer}.}
  \label{tab:app-paired}
  \centering
  \small
\setlength{\tabcolsep}{3pt}
  \resizebox{\linewidth}{!}{%
  \begin{tabular}{llrrrr}
    \toprule
    \textbf{Model} & \textbf{Benchmark} & \textbf{SV $-$ Base} & \textbf{SFT $-$ Base} & \textbf{OPRSD $-$ Base} & \textbf{OPRSD $-$ SFT} \\
    \midrule
    Qwen3-VL-8B & EB-ALF & \shortstack{$+4.67$\\{[$+0.65$, $+8.80$]}} & \shortstack{$+24.00$\\{[$+17.87$, $+30.19$]}} & \shortstack{$+23.33$\\{[$+16.78$, $+29.89$]}} & \shortstack{$-0.67$\\{[$-5.54$, $+4.01$]}} \\
    Qwen3-VL-8B & EB-Man & \shortstack{$+2.63$\\{[$-3.18$, $+8.53$]}} & \shortstack{$-5.26$\\{[$-11.01$, $+0.41$]}} & \shortstack{$+5.26$\\{[$+0.43$, $+10.34$]}} & \shortstack{$+10.53$\\{[$+3.47$, $+17.45$]}} \\
    Qwen3-VL-4B & EB-ALF & \shortstack{$+3.67$\\{[$-1.08$, $+8.67$]}} & \shortstack{$+33.00$\\{[$+25.71$, $+40.42$]}} & \shortstack{$+42.67$\\{[$+35.27$, $+50.17$]}} & \shortstack{$+9.67$\\{[$+2.82$, $+16.39$]}} \\
    Qwen3-VL-4B & EB-Man & \shortstack{$-5.26$\\{[$-11.79$, $+1.30$]}} & \shortstack{$-12.72$\\{[$-19.59$, $-5.50$]}} & \shortstack{$+18.42$\\{[$+10.53$, $+26.45$]}} & \shortstack{$+31.14$\\{[$+24.34$, $+37.76$]}} \\
    InternVL3-8B & EB-ALF & \shortstack{$+0.33$\\{[$-4.58$, $+5.19$]}} & \shortstack{$+26.67$\\{[$+15.70$, $+36.96$]}} & \shortstack{$-6.33$\\{[$-14.84$, $+2.36$]}} & \shortstack{$-33.00$\\{[$-43.01$, $-22.26$]}} \\
    InternVL3-8B & EB-Man & \shortstack{$+3.51$\\{[$-2.67$, $+9.80$]}} & \shortstack{$+2.19$\\{[$-4.08$, $+8.51$]}} & \shortstack{$+22.37$\\{[$+15.00$, $+30.09$]}} & \shortstack{$+20.18$\\{[$+13.27$, $+27.47$]}} \\
    \bottomrule
  \end{tabular}%
  }
\end{table}

\begin{table}[htbp]
\centering
\small
\setlength{\tabcolsep}{4pt}
\caption{Strict accuracy on source validation and test sets, with test output validity. Counts show correct predictions over the relevant denominator, or the number of invalid outputs. Gap is validation minus test accuracy computed from the displayed percentages, in pp. Valid-only accuracy excludes invalid outputs from the test denominator.}
\label{tab:app-valfinal}
\resizebox{\linewidth}{!}{%
\begin{tabular}{lllrrrrr}
\toprule
Model & Bench & Selector & Validation & Test & \shortstack{Gap\\(pp)} & Invalid & Valid-only \\
\midrule
Qwen3-VL-8B & EB-ALF & Base & 48.48 (48/99) & 49.33 (148/300) & -0.85 & 7.33 (22) & 53.24 (148/278) \\
Qwen3-VL-8B & EB-ALF & SV & -- & 54.00 (162/300) & -- & 9.00 (27) & 59.34 (162/273) \\
Qwen3-VL-8B & EB-ALF & SFT & 67.68 (67/99) & 73.33 (220/300) & -5.65 & 1.67 (5) & 74.58 (220/295) \\
Qwen3-VL-8B & EB-ALF & OPRSD & 72.73 (72/99) & 72.67 (218/300) & +0.06 & 2.67 (8) & 74.66 (218/292) \\
Qwen3-VL-8B & EB-Man & Base & 60.71 (34/56) & 67.11 (153/228) & -6.40 & 6.14 (14) & 71.50 (153/214) \\
Qwen3-VL-8B & EB-Man & SV & 69.64 (39/56) & 69.74 (159/228) & -0.10 & 1.75 (4) & 70.98 (159/224) \\
Qwen3-VL-8B & EB-Man & SFT & 60.71 (34/56) & 61.84 (141/228) & -1.13 & 9.21 (21) & 68.12 (141/207) \\
Qwen3-VL-8B & EB-Man & OPRSD & 80.36 (45/56) & 72.37 (165/228) & +7.99 & 2.19 (5) & 73.99 (165/223) \\
Qwen3-VL-4B & EB-ALF & Base & 24.24 (24/99) & 25.33 (76/300) & -1.09 & 8.33 (25) & 27.64 (76/275) \\
Qwen3-VL-4B & EB-ALF & SV & 24.24 (24/99) & 29.00 (87/300) & -4.76 & 10.33 (31) & 32.34 (87/269) \\
Qwen3-VL-4B & EB-ALF & SFT & 54.55 (54/99) & 58.33 (175/300) & -3.78 & 5.67 (17) & 61.84 (175/283) \\
Qwen3-VL-4B & EB-ALF & OPRSD & 69.70 (69/99) & 68.00 (204/300) & +1.70 & 16.00 (48) & 80.95 (204/252) \\
Qwen3-VL-4B & EB-Man & Base & 69.64 (39/56) & 56.14 (128/228) & +13.50 & 3.51 (8) & 58.18 (128/220) \\
Qwen3-VL-4B & EB-Man & SV & 64.29 (36/56) & 50.88 (116/228) & +13.41 & 6.14 (14) & 54.21 (116/214) \\
Qwen3-VL-4B & EB-Man & SFT & 66.07 (37/56) & 43.42 (99/228) & +22.65 & 5.26 (12) & 45.83 (99/216) \\
Qwen3-VL-4B & EB-Man & OPRSD & 82.14 (46/56) & 74.56 (170/228) & +7.58 & 0.44 (1) & 74.89 (170/227) \\
InternVL3-8B & EB-ALF & Base & 39.39 (39/99) & 41.00 (123/300) & -1.61 & 6.00 (18) & 43.62 (123/282) \\
InternVL3-8B & EB-ALF & SV & 46.46 (46/99) & 41.33 (124/300) & +5.13 & 6.67 (20) & 44.29 (124/280) \\
InternVL3-8B & EB-ALF & SFT & 63.64 (63/99) & 67.67 (203/300) & -4.03 & 2.67 (8) & 69.52 (203/292) \\
InternVL3-8B & EB-ALF & OPRSD & 38.38 (38/99) & 34.67 (104/300) & +3.71 & 27.67 (83) & 47.93 (104/217) \\
InternVL3-8B & EB-Man & Base & 25.00 (14/56) & 21.49 (49/228) & +3.51 & 29.82 (68) & 30.63 (49/160) \\
InternVL3-8B & EB-Man & SV & 30.36 (17/56) & 25.00 (57/228) & +5.36 & 22.81 (52) & 32.39 (57/176) \\
InternVL3-8B & EB-Man & SFT & 37.50 (21/56) & 23.68 (54/228) & +13.82 & 21.05 (48) & 30.00 (54/180) \\
InternVL3-8B & EB-Man & OPRSD & 64.29 (36/56) & 43.86 (100/228) & +20.43 & 11.40 (26) & 49.50 (100/202) \\
\bottomrule
\end{tabular}%
}
\par\smallskip
\begin{minipage}{\linewidth}\footnotesize
Several selectors have larger positive validation-to-test gaps on EB-Manipulation than on EB-ALF. Strict test accuracy includes invalid outputs as errors. Valid-only accuracy describes performance on the subset of outputs with a recognized skill name.
\end{minipage}
\end{table}

\clearpage
\section{Prompt Templates}
\label{app:prompts}

We report the message-level prompts used in the formal semantic-name
experiments. Angle-bracketed uppercase text denotes an instance-specific
field. Qwen3-VL and InternVL render the same messages with their native chat
templates, so model-specific control tokens are omitted. Each model uses its
official processor and chat template.

\subsection{Public Selector Prompt}

All Base, Probe, steering vector, SFT, and OPRSD runs share the following public selector
prompt. In the formal experiments, each visible identifier is the semantic
skill name. Skill library order can vary across requests.

\begin{lstlisting}[style=prompt]
[SYSTEM]
You are a skill selector for an embodied agent. Choose exactly one skill using the task instruction, the initial image, and the Level-1 skill metadata below. Continue the already-open reasoning section with 2 to 5 concise English sentences totaling roughly 40 to 100 tokens, close it with </reasoning>, then output one final decision exactly as <skill>VISIBLE_ID</skill>. Do not output anything after the final decision.

Available skills:
- ID `<SKILL_NAME_1>`: <SKILL_DESCRIPTION_1>
- ID `<SKILL_NAME_2>`: <SKILL_DESCRIPTION_2>
...
- ID `<SKILL_NAME_24>`: <SKILL_DESCRIPTION_24>

[USER]
<INITIAL_RGB_IMAGE>
Task instruction:
<TASK_INSTRUCTION>

[ASSISTANT PREFIX]
<reasoning>
\end{lstlisting}

The complete output contract is shown below. The harness prefills the opening
\texttt{<reasoning>} tag, and the selector generates the remaining text.

\begin{lstlisting}[style=prompt]
<reasoning><PUBLIC_RATIONALE></reasoning>
<skill><SELECTED_SKILL_NAME></skill>
\end{lstlisting}

\subsection{Probe and Steering Prompt Usage}

Both Probes use the public selector prompt above. The pre-rationale Probe reads
the public prompt representation before generation. The post-rationale Probe
reads the freely generated rationale before the skill identifier. Neither
Probe appends a candidate skill to the prompt.

steering vector construction also starts from the public selector prompt. For every
steering-eligible source-training request, the correct and matched-hard-sibling
rationales are teacher-forced separately after the prefixed
\texttt{<reasoning>} tag. EB-Manipulation has 238 eligible pairs; two training
requests without a visually supported sibling rationale are omitted.

\begin{lstlisting}[style=prompt]
[POSITIVE CONTINUATION]
<CORRECT_RATIONALE></reasoning>
<skill>

[NEGATIVE CONTINUATION]
<MATCHED_HARD_SIBLING_RATIONALE></reasoning>
<skill>
\end{lstlisting}

Both continuations stop at the opening \texttt{<skill>} tag. No gold or
sibling skill identifier is teacher-forced during direction construction. steering vector
inference uses the unchanged public selector prompt.

\subsection{Matched SFT and OPRSD Views}

Matched SFT uses the public selector prompt and supervises the suffix after
the prefixed \texttt{<reasoning>} tag.

\begin{lstlisting}[style=prompt]
<CORRECT_RATIONALE></reasoning>
<skill><GOLD_SKILL_NAME></skill>
\end{lstlisting}

The public OPRSD view is exactly the public selector prompt. The privileged
view retains the same system message, image, skill library, and assistant prefix,
and appends the following block to the user message after the task
instruction.

\begin{lstlisting}[style=prompt]
<privileged_solution>
correct_rationale: <CORRECT_RATIONALE>
correct_answer: "<GOLD_SKILL_NAME>"
</privileged_solution>
\end{lstlisting}

The public and privileged views then replay the same on-policy response token
sequence produced by the current selector. The privileged pass supplies
detached representation targets and does not generate a separate response.

\subsection{Rationale Authoring Prompt}

We generated source-training and source-validation rationales with
\texttt{gpt-5.6-sol} at \texttt{xhigh} reasoning effort. The following listing
presents the semantic-only form of the authoring instructions. One initial RGB
image was attached for each request in the supplied JSON list.

\begin{lstlisting}[style=prompt]
You are a bounded dispatched subagent for rationale authoring. Do not inspect files, invoke skills, call tools, browse, or perform any task outside the supplied requests.

You receive a JSON list of source-only authoring requests. Exactly one initial RGB image is attached for each request, in the same order as the list. Each request contains a public instruction, the full 24-card canonical semantic catalog, and two authoring-only cards: the correct card and its matched hard sibling. The authoring-only fields are supervision for this call and must not be described as fields available to the selector. Author one rationale for the canonical semantic catalog; do not discuss downstream answer IDs.

Return exactly one JSON object with this shape and no Markdown or commentary:
{"items":[{"request_id":"copied exactly from input","correct_sentences":["sentence 1","sentence 2"],"negative_sentences":["sentence 1","sentence 2"]}]}

Return exactly one output item for every input request, preserve input order, and copy each `request_id` exactly. Do not add keys.

For every request, `correct_sentences` must contain the correct rationale. For `method_train`, `negative_sentences` must contain the matched-sibling negative rationale. For `method_validation`, `negative_sentences` must be an empty array.

Apply all of these rules independently to each non-empty sentence array:

- Use 2 to 5 array elements, with exactly one complete English sentence in each element.
- Join the elements with one ASCII space. The joined text must contain 40 to 100 tokens inclusive under the project Qwen/Qwen3-VL-8B-Instruct tokenizer with special tokens disabled.
- Do not include an exact skill name or canonical skill ID from the request. Paraphrase the relevant behavior and distinction instead.
- Ground the explanation only in the public instruction, the corresponding attached initial image, and the card descriptions. Do not invent a hidden state, completed action, later observation, or trajectory outcome.
- Do not include XML tags, an answer ID, a skill label, or meta-commentary about authoring.

The correct rationale must explain why the requested action, binding cue, state change, or terminal condition supports the authoring-only correct card. It should identify the decisive distinction from the matched hard sibling without naming either card.

For `method_train`, the matched-sibling negative rationale must be a coherent close alternative that supports the matched hard sibling. Preserve the shared action family, plausibly misread or underweight the decisive distinction, and emphasize the sibling's different binding cue or terminal condition. Do not call it negative, incorrect, hypothetical, or a deliberate mistake, and do not replace it with an unrelated or nonsensical rationale.

When the matched sibling relies on an incidental visual cue, describe how that cue could attract or misdirect the selection without claiming that it uniquely identifies an object unless the instruction and image truly make it unique. Never invent a distinctive shape, color, relation, container, or endpoint that is not visible or stated.

REQUESTS JSON
{{REQUESTS_JSON}}
\end{lstlisting}

Generated rationales were reviewed against the frozen authoring rubric.
Review used human or dispatched-subagent inspection and did not introduce a
separate model-facing reviewer prompt. Failed items were regenerated rather
than silently edited.

\clearpage
\section{Skill Metadata}
\label{app:skill-metadata}

The selector observes only the semantic \texttt{name} and \texttt{description}
shown below. Group headings describe evaluator-side roles and are not included
in the selector prompt. The editorial grouping here is independent of the
per-request skill library presentation order.

\subsection{EB-ALF Household Skills}

\subsubsection{Gold-Capable Mission Skills}

\paragraph{\texttt{direct-single-delivery}.}
Use when one target, in its requested form, must finish directly inside or on
one named destination instance. No cleaning, heating, or cooling operation is
requested; no carrier condition and no lamp condition is requested.

\paragraph{\texttt{direct-pair-delivery}.}
Use when two distinct targets, each in its requested form, must finish directly
inside or on one named destination instance shared by them. No cleaning,
heating, or cooling operation is requested; no carrier condition and no lamp
condition is requested.

\paragraph{\texttt{clean-target-and-deliver}.}
Use when one target, in its requested form, must be cleaned in a sink and the
same cleaned identity must finish directly inside or on one named destination
instance. No carrier condition and no lamp condition is requested.

\paragraph{\texttt{heat-target-and-deliver}.}
Use when one target, in its requested form, must be heated in a microwave and
the same heated identity must finish directly inside or on one named
destination instance. No carrier condition and no lamp condition is requested.

\paragraph{\texttt{cool-target-and-deliver}.}
Use when one target, in its requested form, must be cooled in a fridge and the
same cooled identity must finish directly inside or on one named destination
instance. No carrier condition and no lamp condition is requested.

\paragraph{\texttt{nested-carrier-delivery}.}
Use when one target, in its requested form, must remain nested in one named
movable carrier, and that carrier must finish at one named destination
instance. No cleaning, heating, or cooling operation is requested; no lamp
condition is requested.

\paragraph{\texttt{illuminated-held-object-examination}.}
Use when one target, in its requested form, must finish held while at least one
visible requested-type light is switched on. No cleaning, heating, or cooling
operation is requested; no destination condition and no carrier condition is
requested.

\subsubsection{Hard Siblings}

\paragraph{\texttt{requested-form-target-in-hand}.}
Use when one target, in its requested form, must finish held outside one named
destination instance. No cleaning, heating, or cooling operation is requested;
no carrier condition and no lamp condition is requested.

\paragraph{\texttt{target-on-distinct-work-surface}.}
Use when one target, in its requested form, must finish directly on one named
staging surface that is distinct from one named destination instance and not
contained in the final destination. No cleaning, heating, or cooling operation
is requested; no carrier condition and no lamp condition is requested.

\paragraph{\texttt{one-delivered-one-held}.}
Use when two distinct targets, each in its requested form, must have split
endpoints; one must finish directly inside or on one named destination
instance, and the other must finish held. No cleaning, heating, or cooling
operation is requested; no carrier condition and no lamp condition is
requested.

\paragraph{\texttt{split-pair-delivery}.}
Use when two distinct targets, each in its requested form, must finish directly
at separate destinations, one at each of two distinct named destination
instances. No cleaning, heating, or cooling operation is requested; no carrier
condition and no lamp condition is requested.

\paragraph{\texttt{loaded-carrier-held-for-delivery}.}
Use when one target, in its requested form, must remain nested in one named
movable carrier, and that loaded carrier must finish held outside one named
destination instance. No cleaning, heating, or cooling operation is requested;
no lamp condition is requested.

\paragraph{\texttt{cleaned-target-in-hand}.}
Use when one target, in its requested form, must be cleaned in a sink and the
same cleaned identity must finish held outside one named destination instance.
No carrier condition and no lamp condition is requested.

\paragraph{\texttt{heated-target-in-hand}.}
Use when one target, in its requested form, must be heated in a microwave and
the same heated identity must finish held outside one named destination
instance. No carrier condition and no lamp condition is requested.

\paragraph{\texttt{cooled-target-in-hand}.}
Use when one target, in its requested form, must be cooled in a fridge and the
same cooled identity must finish held outside one named destination instance.
No carrier condition and no lamp condition is requested.

\paragraph{\texttt{visible-light-only}.}
Use when no target is required and the hand must finish empty while at least
one visible requested-type light is switched on. No cleaning, heating, or
cooling operation is requested; no destination condition and no carrier
condition is requested.

\paragraph{\texttt{held-target-with-visible-light-off}.}
Use when one target, in its requested form, must finish held while at least one
requested-type light is visible and every visible requested-type light is
switched off. No cleaning, heating, or cooling operation is requested; no
destination condition and no carrier condition is requested.

\paragraph{\texttt{separate-target-and-carrier-delivery}.}
Use when one target, in its requested form, and one named movable carrier must
each finish directly inside or on one named destination instance, with the
target not nested in the carrier. No cleaning, heating, or cooling operation is
requested; no lamp condition is requested.

\subsubsection{Background Procedures}

\paragraph{\texttt{systematic-hidden-target-search}.}
Use when one requested hidden target must finish visible and reachable after
searching candidate openable receptacles.

\paragraph{\texttt{inspect-and-restore-container}.}
Use when one named openable container must finish in its original access state
after inspection, with all contents left unmoved.

\paragraph{\texttt{stage-target-and-acquire-tool}.}
Use when one held target must finish staged on a stable surface while one
required household tool finishes held before use.

\paragraph{\texttt{inspect-and-bind-openable-instance}.}
Use when one requested openable receptacle among same-type candidates must
finish identified and selected through an available find handle.

\paragraph{\texttt{recover-hidden-interaction}.}
Use when one previously failed household interaction must finish successfully
after restoring its target, access, and action preconditions.

\paragraph{\texttt{restore-appliance-safe-state}.}
Use when one named appliance must finish inactive and, when openable, closed
after all required content interactions are complete.

\subsection{EB-Manipulation Skills}

\subsubsection{Gold-Capable Skills}

\paragraph{\texttt{relative-location-guided-object-transfer}.}
Use for a pick-and-place request whose target object and destination are bound
by relative locations in the task-facing frame used by the current instruction
and observation interface. Carry the grasped object into the container interior
before release; do not use for an opening-aligned gravity drop.

\paragraph{\texttt{shape-guided-object-transfer}.}
Use for a pick-and-place request whose movable target is bound by geometric
shape and destination by color. Carry the grasped object into the container
interior before release; do not use for an opening-aligned gravity drop.

\paragraph{\texttt{color-guided-ordered-stacking}.}
Use for a stacking request whose ordered object roles are bound by named
colors. Preserve the stated sequence from base to top; shape, size, and
relative location are incidental unless the request makes them identifying.

\paragraph{\texttt{relative-location-guided-ordered-stacking}.}
Use for a stacking request whose two ordered members are each identified within
a named shape peer class by a relative location in the task-facing frame used
by the current instruction and observation interface. Bind shape class before
relation and preserve the stated order.

\paragraph{\texttt{color-guided-sorter-insertion}.}
Use for a shape-sorter insertion request where shape binds the object class and
matching opening, while color selects the requested instance among same-shape
objects.

\paragraph{\texttt{relative-location-guided-sorter-insertion}.}
Use for a shape-sorter insertion request where geometric shape identifies the
object class and matching opening, while a relative location in the task-facing
frame used by the current instruction and observation interface selects the
requested same-shape instance.

\paragraph{\texttt{relative-location-guided-surface-wiping}.}
Use for a surface-wiping request whose target region is bound by a relative
location in the task-facing frame used by the current instruction and
observation interface. The cue selects the region; use one straight
boundary-to-boundary pass along its local x-axis, the same wiping motion used
for every target cue.

\paragraph{\texttt{orientation-guided-surface-wiping}.}
Use when a surface-wiping target region is identified by its main orientation
or by an axis-aligned requested stroke direction. The cue selects the region;
use one straight boundary-to-boundary pass along its local x-axis. A signed
direction parameterizes traversal order within the same one-pass workflow.

\subsubsection{Same-Family Distractors}

\paragraph{\texttt{color-guided-object-transfer}.}
Use for a pick-and-place request whose target object and destination are bound
by named colors. Carry the grasped object into the container interior before
release; do not use for an opening-aligned gravity drop.

\paragraph{\texttt{size-guided-object-transfer}.}
Use for a pick-and-place request whose object and container are bound by
comparative size. Carry the grasped object into the container interior before
release; do not use for an opening-aligned gravity drop.

\paragraph{\texttt{shape-guided-ordered-stacking}.}
Use for a stacking request where named geometric shapes alone uniquely identify
the ordered members. Do not use when relative location distinguishes an
instance within a same-shape peer class. Preserve the stated base-to-top
sequence.

\paragraph{\texttt{size-guided-ordered-stacking}.}
Use for a stacking request with exactly two requested size-ranked objects in a
stated order. Rank the candidates together, stack only the named pair, and
allow an unrequested third object, including a medium object, to remain outside
the stack.

\paragraph{\texttt{shape-guided-sorter-insertion}.}
Use for a shape-sorter insertion request where a named geometric shape alone
uniquely selects the movable object and its matching opening. Do not use when
color or relative location disambiguates an instance among same-shape peers.

\paragraph{\texttt{color-guided-surface-wiping}.}
Use for a surface-wiping request whose target region is bound by a named color.
The cue selects the region; use one straight boundary-to-boundary pass along
its local x-axis, the same wiping motion used for every target cue.

\paragraph{\texttt{shape-guided-surface-wiping}.}
Use for a surface-wiping request whose target region is bound by a named
geometric shape. The cue selects the region; use one straight
boundary-to-boundary pass along its local x-axis, the same wiping motion used
for every target cue.

\paragraph{\texttt{size-guided-surface-wiping}.}
Use for a surface-wiping request whose target region is bound by comparative
size. The cue selects the region; use one straight boundary-to-boundary pass
along its local x-axis, the same wiping motion used for every target cue.

\subsubsection{Background Action Families}

\paragraph{\texttt{color-guided-opening-aligned-drop}.}
Use for a gravity-drop request whose elongated object and receiving container
are bound by named colors. Align the held object with the container opening and
release above it; do not lower it into the interior as an ordinary placement.

\paragraph{\texttt{relative-location-guided-opening-aligned-drop}.}
Use for a gravity-drop request whose elongated object and receiving container
are bound by relative locations in the task-facing frame used by the current
instruction and observation interface. Align the held object with the
container opening and release above it; do not lower it into the interior as an
ordinary placement.

\paragraph{\texttt{size-guided-opening-aligned-drop}.}
Use for a gravity-drop request whose elongated object and receiving container
are bound by comparative size. Align the held object with the container opening
and release above it; do not lower it into the interior as an ordinary
placement.

\paragraph{\texttt{color-guided-controlled-pouring}.}
Use for a pouring request whose source and receiving vessels are bound by named
colors. Keep the source upright above the receiver, then tilt it to transfer
liquid without releasing the source vessel.

\paragraph{\texttt{relative-location-guided-controlled-pouring}.}
Use for a pouring request whose source and receiving vessels are bound by
relative locations in the task-facing frame used by the current instruction
and observation interface. Keep the source upright above the receiver, then
tilt it to transfer liquid without releasing the source vessel.

\paragraph{\texttt{size-guided-controlled-pouring}.}
Use for a pouring request whose source and receiving vessels are bound by
comparative size. Keep the source upright above the receiver, then tilt it to
transfer liquid without releasing the source vessel.

\paragraph{\texttt{drawer-state-adjustment}.}
Use for a request to fully or partly open or close a named sliding drawer.
Grasp its handle and move along the drawer slide; do not swing it like a hinged
panel.

\paragraph{\texttt{latched-door-state-adjustment}.}
Use for a request to fully or partly open or close a latched hinged door. If it
starts closed, turn the handle before hinge motion; if it starts open, close it
directly. Do not use for an unlatched door.

\newpage
\section*{NeurIPS Paper Checklist}

\begin{enumerate}

\item {\bf Claims}
    \item[] Question: Do the main claims made in the abstract and introduction accurately reflect the paper's contributions and scope?
    \item[] Answer: \answerYes{} %
    \item[] Justification: The abstract and Section~\ref{sec:intro} state the findings supported by Sections~\ref{sec:decodable}, \ref{sec:library}, and \ref{sec:training}. The experiments cover three models and two benchmarks, with post-training metadata analyses focused on Qwen3-VL-8B.

\item {\bf Limitations}
    \item[] Question: Does the paper discuss the limitations of the work performed by the authors?
    \item[] Answer: \answerYes{} %
    \item[] Justification: Section~\ref{sec:conclusion} discusses the fixed, benchmark-informed skill libraries, small training and validation sets, and open questions about transfer to new libraries and downstream task execution.

\item {\bf Theory assumptions and proofs}
    \item[] Question: For each theoretical result, does the paper provide the full set of assumptions and a complete (and correct) proof?
    \item[] Answer: \answerNA{} %
    \item[] Justification: The paper contains no theoretical results.

    \item {\bf Experimental result reproducibility}
    \item[] Question: Does the paper fully disclose all the information needed to reproduce the main experimental results of the paper to the extent that it affects the main claims and/or conclusions of the paper (regardless of whether the code and data are provided or not)?
    \item[] Answer: \answerYes{} %
    \item[] Justification: Appendix~\ref{app:experimental-details} gives data construction, prompts, probe and steering settings, training hyperparameters, and checkpoint selection; Appendix~\ref{app:skill-metadata} lists both skill libraries verbatim; Appendix~\ref{app:diagnostics} reports every diagnostic table.

\item {\bf Open access to data and code}
    \item[] Question: Does the paper provide open access to the data and code, with sufficient instructions to faithfully reproduce the main experimental results, as described in supplemental material?
    \item[] Answer: \answerNo{} %
    \item[] Justification: Code and data are not released at submission time. The skill libraries, prompt templates, and all settings needed to rebuild the experiments are given in the appendices.

\item {\bf Experimental setting/details}
    \item[] Question: Does the paper specify all the training and test details (e.g., data splits, hyperparameters, how they were chosen, type of optimizer) necessary to understand the results?
    \item[] Answer: \answerYes{} %
    \item[] Justification: Data splits, models, decoding, probe layers and regularization, steering layers and scale, and the optimizer, schedule, batch size, and checkpoint selection for SFT and OPRSD are given in Section~\ref{sec:setting} and Appendix~\ref{app:experimental-details}.

\item {\bf Experiment statistical significance}
    \item[] Question: Does the paper report error bars suitably and correctly defined or other appropriate information about the statistical significance of the experiments?
    \item[] Answer: \answerYes{} %
    \item[] Justification: Table~\ref{tab:app-paired} reports paired differences in strict test accuracy between the base, steering, and trained selectors, with 95\% bootstrap intervals over physical groups using 10{,}000 draws.

\item {\bf Experiments compute resources}
    \item[] Question: For each experiment, does the paper provide sufficient information on the computer resources (type of compute workers, memory, time of execution) needed to reproduce the experiments?
    \item[] Answer: \answerYes{} %
    \item[] Justification: Appendix~\ref{app:experimental-details} states that training uses bfloat16 FSDP2 on three NVIDIA A6000 GPUs and gives the number of updates per run; probing and library-editing experiments are inference only on single A6000 GPUs.
    
\item {\bf Code of ethics}
    \item[] Question: Does the research conducted in the paper conform, in every respect, with the NeurIPS Code of Ethics \url{https://neurips.cc/public/EthicsGuidelines}?
    \item[] Answer: \answerYes{} %
    \item[] Justification: The research uses public benchmarks and open models and conforms to the NeurIPS Code of Ethics.

\item {\bf Broader impacts}
    \item[] Question: Does the paper discuss both potential positive societal impacts and negative societal impacts of the work performed?
    \item[] Answer: \answerNA{} %
    \item[] Justification: The paper analyzes how agents select skills from metadata in simulated embodied benchmarks and has no direct societal impact beyond improving the reliability of such agents.
    
\item {\bf Safeguards}
    \item[] Question: Does the paper describe safeguards that have been put in place for responsible release of data or models that have a high risk for misuse (e.g., pre-trained language models, image generators, or scraped datasets)?
    \item[] Answer: \answerNA{} %
    \item[] Justification: The paper releases no models or datasets that pose a risk of misuse.

\item {\bf Licenses for existing assets}
    \item[] Question: Are the creators or original owners of assets (e.g., code, data, models), used in the paper, properly credited and are the license and terms of use explicitly mentioned and properly respected?
    \item[] Answer: \answerYes{} %
    \item[] Justification: EmbodiedBench, ALFRED, VLMbench, Qwen3-VL, and InternVL3 are cited in Section~\ref{sec:setting} and Appendix~\ref{app:experimental-details} and are used under their public licenses.

\item {\bf New assets}
    \item[] Question: Are new assets introduced in the paper well documented and is the documentation provided alongside the assets?
    \item[] Answer: \answerNA{} %
    \item[] Justification: No assets are released; the two skill libraries and the prompts appear in the appendices.

\item {\bf Crowdsourcing and research with human subjects}
    \item[] Question: For crowdsourcing experiments and research with human subjects, does the paper include the full text of instructions given to participants and screenshots, if applicable, as well as details about compensation (if any)? 
    \item[] Answer: \answerNA{} %
    \item[] Justification: The paper involves neither crowdsourcing nor human subjects.

\item {\bf Institutional review board (IRB) approvals or equivalent for research with human subjects}
    \item[] Question: Does the paper describe potential risks incurred by study participants, whether such risks were disclosed to the subjects, and whether Institutional Review Board (IRB) approvals (or an equivalent approval/review based on the requirements of your country or institution) were obtained?
    \item[] Answer: \answerNA{} %
    \item[] Justification: The paper involves no human subjects.

\item {\bf Declaration of LLM usage}
    \item[] Question: Does the paper describe the usage of LLMs if it is an important, original, or non-standard component of the core methods in this research? Note that if the LLM is used only for writing, editing, or formatting purposes and does \emph{not} impact the core methodology, scientific rigor, or originality of the research, declaration is not required.
    \item[] Answer: \answerYes{} %
    \item[] Justification: The reviewed rationales used for steering, SFT, and OPRSD were authored with an LLM under the protocol in Appendix~\ref{app:experimental-details}; LLMs were otherwise used only for writing assistance.

\end{enumerate}

\end{document}